\documentclass[10pt,letterpaper,twocolumn]{article}
\usepackage[margin=1in]{geometry}
\usepackage[T1]{fontenc}
\usepackage{mathptmx}
\usepackage{helvet}
\usepackage{courier}
\usepackage{graphicx}
\usepackage[hyphens]{url}
\usepackage[authoryear,round]{natbib}
\setcitestyle{aysep={}}
\let\cite\citep

\usepackage{caption}
\usepackage{amsmath,amssymb}
\usepackage{booktabs}
\usepackage{array}
\usepackage{placeins}
\usepackage{xcolor}
\usepackage{multirow,makecell,tabularx}
\newcolumntype{Y}{>{\raggedright\arraybackslash}X}
\newcommand{\tok}[1]{\texttt{\detokenize{#1}}}
\newcommand{\placeholder}[1]{\textnormal{[#1]}}
\usepackage{hyperref}
\hypersetup{hidelinks,pdftitle={Design and Analysis of Nano Medical Foundation Models},pdfauthor={Yen-Che Hsiao, Abhishek Dutta}}
\title{Design and Analysis of Nano Medical Foundation Models}
\author{Yen-Che Hsiao and Abhishek Dutta\\
\normalsize Department of Electrical and Computer Engineering\\
\normalsize University of Connecticut\\
\normalsize Storrs, CT 06269, USA\\
\normalsize\texttt{yen-che.hsiao@uconn.edu}}
\date{}

\begin{document}

\maketitle

\begin{abstract}
This study proposes a reproducible workflow for designing and analyzing sub-100-million-parameter decoder-only language models (LMs) from scratch for medical question answering (QA). The workflow integrates synthetic data generation, architectural hyperparameter tuning, and a three-level evaluation methodology measuring training-set memorization, paraphrase generalization, and knowledge-based generalization. A synthetic dataset of approximately 318,000 samples was generated using Qwen3-14B as the teacher model, and hyperparameter tuning led to the selection of a 51.5-million-parameter architecture. Evaluated on a gold-standard dataset using ChatGPT-5, the proposed model correctly answered 38\% of questions, compared to 13\% achieved by BioGPT (347M parameters)—demonstrating that a tailored small model can outperform a domain-specific model nearly seven times its size. Across all capability levels, English fluency and grammatical correctness consistently exceeded 90\%. To demonstrate practical utility for local, low-resource inference, the model was deployed onto a ROBOTIS OP3 humanoid robot for on-device medical QA. Overall, the proposed workflow advances the development of privacy-preserving, edge-deployable nano-scale medical foundation models.
\end{abstract}

\section{Introduction}

Language models (LMs), particularly large language models, have shown a strong performance in medical question-answer (QA) tasks \cite{achiam2023gpt}. Their parameter counts and computational requirements, however, often necessitate remote inference. A small model that executes locally can reduce reliance on a remote service and keep health-related queries on the user's device. This benefit motivates the development of substantially smaller medical LMs for resource-constrained devices.

Reducing the parameter count, however, can limit model capacity \cite{brown2020language}, making it more difficult to learn linguistic structure, domain knowledge, and question-answering behavior concurrently. Several small LMs have been developed on basic question-answering behaviors, including the 0.6B-parameter Qwen3 model \cite{yang2025qwen3}, 135M and 360M SmolLM2 models \cite{allal2025smollm2}, 270M Gemma 3 model \cite{gemmateam2025gemma3technicalreport}, and 140M MobileLLM-R1.5 model \cite{zhao2025mobilellm_r1}. However, their architectural designs and training datasets are only partially disclosed, limiting reproducibility and providing insufficient guidance for developing small LMs.

Thus, this study proposes a reproducible workflow for designing and evaluating sub-100-million-parameter decoder-only LMs for basic medical question answering on resource-constrained edge devices. To ensure the quality and control the length of the training data, the workflow includes a construction of a set of synthetic datasets containing general-knowledge summaries, medical-knowledge summaries, medical QA pairs, and one-turn conversations, and the model is jointly trained on all four data types. The summaries provide general and medical knowledge, while the QA pairs train the model to apply this knowledge to direct questions requiring concise answers and chain-of-thought (CoT) questions requiring multiple reasoning steps. The one-turn conversational dataset supports basic interactions with users. Hyperparameter tuning with held-out validation QA pairs is then used to select the model with the lowest validation loss.


The selected architecture is evaluated at three increasingly demanding capability levels: (1) training-set memorization, measured using the QA pairs in the training set; (2) paraphrase generalization, measured using rephrased training questions that retain the same reference answers; and (3) knowledge-based generalization, measured using unseen QA pairs whose required knowledge is in the training data. The selected architecture is then trained jointly on the complete combined dataset, including the QA pairs previously reserved for validation, and compared with the open-source small medical LM, BioGPT \cite{luo2022biogpt}, on a held-out Gold-standard QA dataset. Finally, the selected model is deployed on the ROBOTIS OP3 humanoid robot to demonstrate local medical question answering on an edge device.


\begin{figure}[!t]
\centering
\includegraphics[width=0.6\columnwidth]{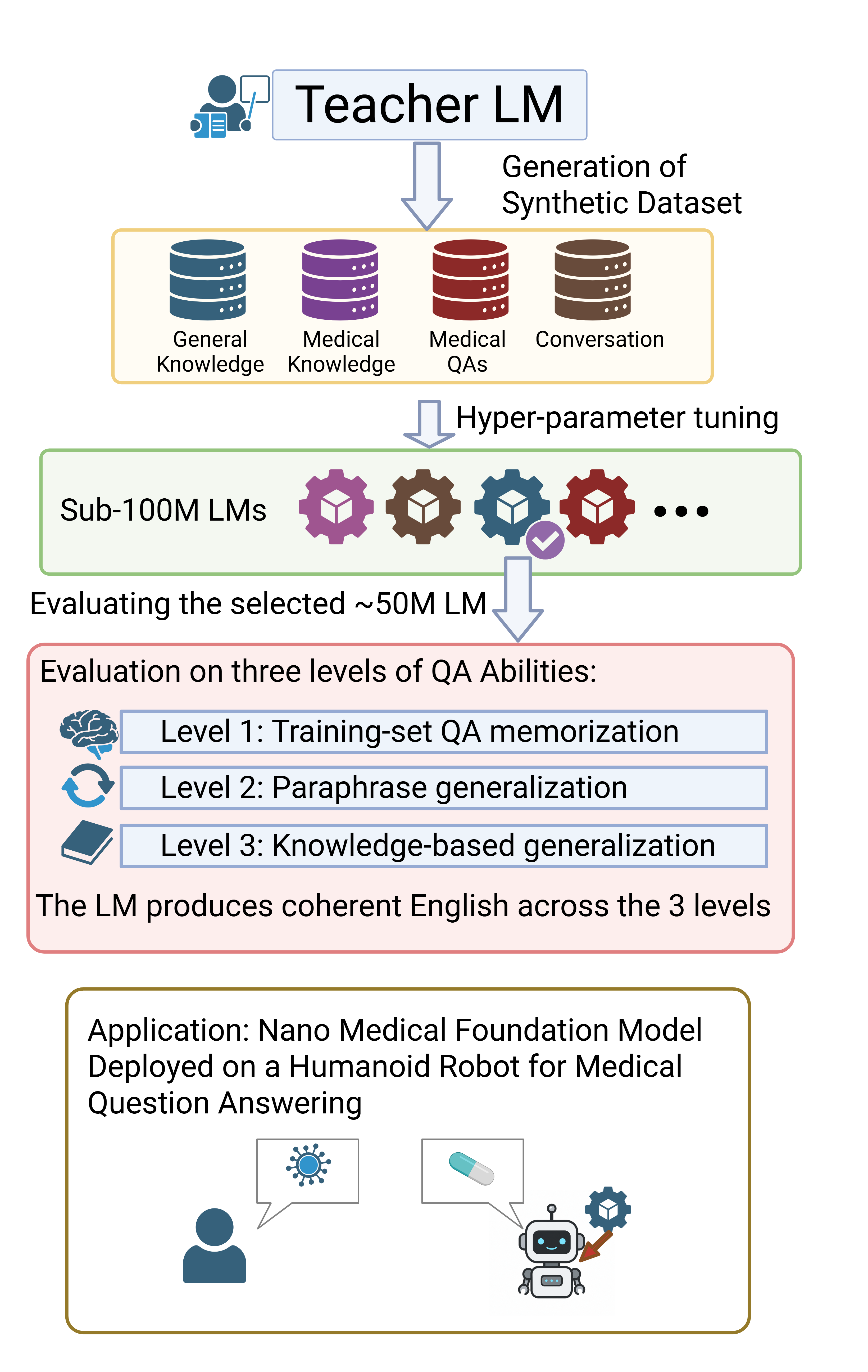}
\caption{Overview of the proposed workflow for synthetic-data construction, selection of a sub-\(100\)-million-parameter architecture, evaluation of the selected model at three levels of medical question-answering capability, and implementation of local inference on a humanoid robot.}
\label{fig:Overview_Small}
\end{figure}

The technical contributions of this work are twofold. First, a reproducible workflow is proposed for designing a sub-\(100\)-million-parameter medical LM using openly available resources, including Qwen3-14B for synthetic-data generation and openly licensed OpenStax textbooks for general-knowledge topics. Second, a three-level evaluation methodology is proposed to distinguish the memorization ability on QA pairs in the training set, the generalization ability to answer paraphrased questions in the training set, and the generalization ability to unseen QA pairs whose relevant medical knowledge was represented in the training set. An overview of the study is presented in Figure~\ref{fig:Overview_Small}.

\section{Related Works}

\citet{vaswani2017attention} introduced the encoder--decoder Transformer, in which attention and feedforward sublayers form each encoder and decoder block. GPT-1 adapted the Transformer into a decoder-only architecture for generative pretraining and downstream tasks \cite{radford2018improving}.


\citet{miao2024specinfer} trained a 68M-parameter LLaMA-style draft model in SpecInfer on Wikipedia and subsets of C4-en and C4-realnewslike, but the paper provides limited details about the model architecture and training procedure. The Pythia suite \citep{biderman2023pythia} includes decoder-only models ranging from 70M to 12B parameters and was designed to support controlled studies of model behavior across scale and training checkpoints.


Synthetic story datasets have been used to train and evaluate small LMs. TinyStories uses short stories generated by larger LMs and supports fluent generation by models with only a few million parameters \cite{eldan2023tinystories}. SimpleStories extends this direction with models from approximately \(1.25\)M to \(35\)M parameters trained using a \(4096\)-token vocabulary, AdamW, gradient clipping, linear warmup, and cosine learning-rate decay \cite{finke2026parameterized}. These studies motivate controlled synthetic data, but their target domain is general narrative generation rather than medical QA.



BioMamba comprises \(130\)M--\(2.7\)B-parameter models obtained by continued pretraining of Mamba2 checkpoints on PubMed, C4, and Wikipedia, followed by fine-tuning for tasks that include biomedical yes/no QA, clinical note completion, and discharge-summary generation \cite{yuebiomamba}. BioGPT is a generative Transformer pretrained on PubMed and evaluated through fine-tuning for relation extraction, yes/no QA, document classification, and text generation \cite{luo2022biogpt}. Instead, this study targets generative free-form medical QA, in which the model must produce a word, phrase, or sentence without selecting from a fixed yes/no or multiple-choice response set.

\section{Methods}

\subsection{Synthetic Data Generation}

Qwen3-14B in thinking mode \cite{yang2025qwen3} served as the teacher for all synthetic general-knowledge, medical-knowledge, medical QA, and conversational samples. Generation used sampling with temperature \(0.6\), top-\(p=0.95\), top-\(k=20\), minimum probability \(0.0\), and at most \(32{,}768\) new tokens. Due to page limit, the prompt templates used for generating the data are left in the Supplementary Document.

\subsubsection{General-Knowledge Dataset}

\begin{figure*}[!t]
\centering
\includegraphics[width=0.9\linewidth]{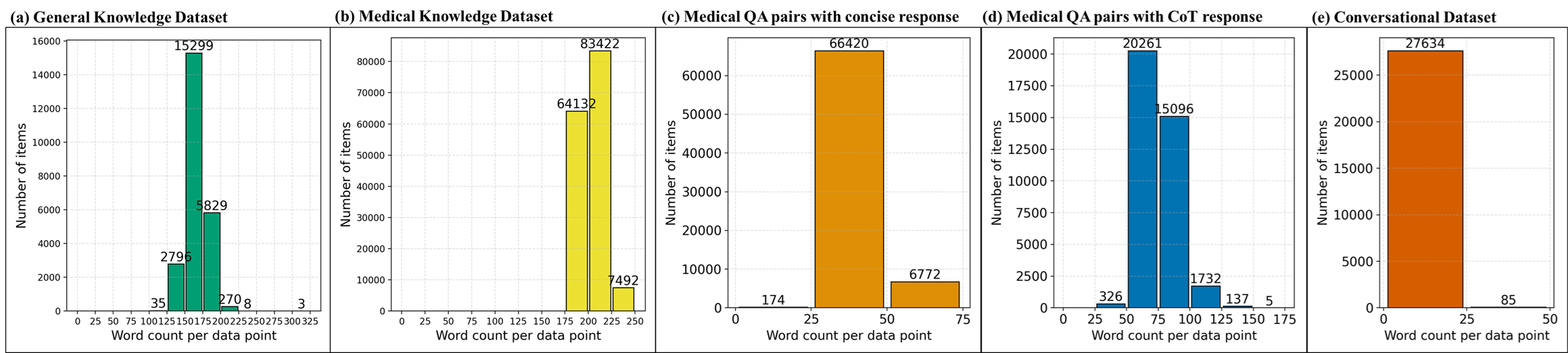}
\caption{Word-count distributions for (a) general-knowledge summaries, (b) medical-knowledge summaries, (c) concise-answer medical QA pairs, (d) CoT medical QA pairs, and (e) one-turn conversations. Each bin spans \(25\) words. 
}
\label{fig:word_count_stats}
\end{figure*}

OpenStax textbooks were used to supply a list of topics for biology, physics, chemistry, mathematics, sociology, philosophy, and history. Each index entry is defined as one topic and was mapped to its corresponding unit, chapter, and section. Table~\ref{tab:general_books} shows the source books and topic counts with a total of \(24{,}240\) topics across the \(7\) subjects. For each topic, the prompt assigned the teacher the role of a professor in the corresponding subject, inserted the hierarchical labels and topic name, and requested one paragraph of a comprehensive and beginner-friendly summary subject to the required output format and length constraints. The resulting \(24{,}240\) accepted summaries form the general-knowledge dataset. Table~\ref{tab:dataset_word_statistics} reports its word-count statistics, and Figure~\ref{fig:word_count_stats} (a) shows its word-count distribution.

\begin{table}[t]
\centering
\scriptsize
\setlength{\tabcolsep}{1.8pt}
\renewcommand{\arraystretch}{0.95}

\resizebox{\columnwidth}{!}{%
\begin{tabular}{@{}lrrrrrr@{}}
\toprule
\textbf{Dataset}
& \(\boldsymbol{N}\)
& \textbf{Total}
& \textbf{Min}
& \textbf{Max}
& \textbf{Mean}
& \textbf{Median} \\
\midrule
General-knowledge summaries
& 24,240 & 4,017,089 & 101 & 308 & 165.72 & 165.00 \\
Medical-knowledge summaries
& 155,046 & 31,485,662 & 181 & 231 & 203.07 & 202.00 \\
Concise-answer medical QA
& 73,366 & 2,986,462 & 20 & 73 & 40.71 & 41.00 \\
CoT medical QA
& 37,557 & 2,809,450 & 35 & 166 & 74.80 & 73.00 \\
One-turn conversations
& 27,719 & 425,902 & 5 & 31 & 15.36 & 15.00 \\
\bottomrule
\end{tabular}%
}
\caption{Word-count statistics for the five serialized synthetic training components. \(N\) denotes the number of samples, and Total denotes the total number of whitespace-separated words, including special tokens. QA denotes question answering, and CoT denotes chain of thought.}
\label{tab:dataset_word_statistics}
\end{table}

\begin{table}[t]
\centering
\scriptsize
\setlength{\tabcolsep}{2pt}
\begin{tabular}{|p{0.19\columnwidth}|p{0.56\columnwidth}|p{0.13\columnwidth}|}
\hline
\textbf{Discipline} & \textbf{Source Book(s)} & \textbf{Topics} \\
\hline
Biology & \textit{Biology 2e}, \cite{clark2018biology} & 4,433 \\
\hline
Physics & \textit{College Physics 2e}, \cite{urone2022college} & 976 \\
\hline
Chemistry & \textit{Chemistry 2e}, \cite{flowers2019chemistry} & 854 \\
\hline
Mathematics & \textit{College Algebra 2e}, \cite{abramson2021college}; \textit{Calculus Volume 1-3}, \cite{strang2016calculus, strang2016calculus2, strang2016calculus3}; \textit{Introductory Statistics 2e}, \cite{illowsky2023introductory} & 1,967 \\
\hline
Sociology & \textit{Introduction to Sociology 3e}, \cite{conerly2021sociology} & 540 \\
\hline
Philosophy & \textit{Introduction to Philosophy}, \cite{smith2022philosophy} & 1,066 \\
\hline
History & \textit{World History, Volume 1: to 1500}, \cite{kordas2023world}; \textit{World History, Volume 2: from 1400}, \cite{kordas2022world2} & 14,404 \\
\hline
\end{tabular}
\caption{OpenStax sources for the general-knowledge summaries. Topics were extracted from index pages and tables of contents and mapped to their corresponding textbook hierarchy before generation. The counts sum to \(24{,}240\) topics.}
\label{tab:general_books}
\end{table}

\subsubsection{Medical Question-Answering Dataset}

Generation of medical data started with the teacher model generating a table of contents and topic list for physiology (\(1{,}608\) topics), anatomy (\(1{,}053\)), pathology (\(1{,}791\)), pharmacology (\(1{,}008\)), molecular biology (\(720\)), microbiology (\(1{,}039\)), biochemistry (\(988\)), and clinical medicine (\(1{,}192\)). The resulting list contains \(8{,}679\) medical topics, which were used to generate medical QA pairs.

For concise-answer QA, the prompt is designed to request the teacher model to generate questions for each topic to contain \(8\) types of questions, including questions beginning with \emph{what}, \emph{which}, \emph{how}, \emph{where}, \emph{why}, or \emph{when}, together with forms in which \emph{what} or \emph{which} appeared elsewhere in the question. The teacher model is prompted to generate questions contained at most \(16\) words and an answer of at most \(65\) words, with at most \(80\) words in the complete pair. Yes/no and multiple-choice questions were excluded. A format violation or banned phrase triggered at most \(2\) retries, and the corresponding generation item was skipped if none of the \(3\) attempts passed all filters. This procedure produced \(73{,}366\) accepted concise-answer QA pairs. Table~\ref{tab:dataset_word_statistics} reports their sample-level statistics, and Figure~\ref{fig:word_count_stats}(c) shows their word-count distribution.

CoT medical QA data was included because it has been shown that the responses containing reasoning text for answering questions derived from  medical textbook can improve medical QA performance across various LMs \cite{Kim2025}. The CoT prompts covered \(4\) reasoning categories: evidence-based inference from symptoms, signs, history, observations, or basic tests; mechanistic explanation through a causal sequence; ordered process or pathway reasoning; and direct application of a rule, criterion, threshold, relationship, or simple formula. The teacher model is prompted to generate questions question contains at most \(24\) words and an answer of at most \(200\) words, with at most \(240\) words in the complete pair. Yes/no and multiple-choice questions were excluded, and the same \(2\)-retry policy was applied. This procedure produced \(37{,}557\) accepted CoT QA pairs. Table~\ref{tab:dataset_word_statistics} reports their sample-level statistics, and Figure~\ref{fig:word_count_stats}(d) shows their word-count distribution. 

\subsubsection{Medical-Knowledge Dataset}

After generating the medical QA dataset, the teacher model generated medical-knowledge summaries based on the accepted QA pairs associated with each topic. Each summary was intended to contain the knowledge required to answer the selected QA pairs for that topic. To expand the medical-knowledge dataset, summary generation was repeated for \(8\) cycles for each medical topic. During each cycle, the teacher model generated summaries centered on different questions associated with the topic. Previously accepted summaries for the same topic were included in subsequent prompts to reduce duplicate content and encourage coverage of distinct information. This procedure produced \(155{,}046\) accepted medical-knowledge summaries. Table~\ref{tab:dataset_word_statistics} reports their word-count statistics, and Figure~\ref{fig:word_count_stats}(b) shows their word-count distribution.


\subsubsection{Conversational Dataset}

Two candidate sets of \(14{,}000\) conversations were generated in batches of \(20\) for basic spoken interaction between a user and a robot assistant. The prompts approximately balanced \(14\) categories covering greetings, conversation initiation, listening readiness, robot identity, small talk, acknowledgements, clarification, correction, capability and limitation statements, noisy speech, and short multi-turn exchanges. One candidate set retained natural variation in user punctuation; the other limited user messages to letters, digits, and spaces to approximate automatic speech-recognition transcripts. Assistant responses retained normal punctuation in both sets.
Only one-turn user--assistant pairs were retained for training and evaluation. The final dataset contains \(27{,}719\) of \(28{,}000\) generated candidates. Table~\ref{tab:dataset_word_statistics} reports its word-count statistics, and Figure~\ref{fig:word_count_stats}(e) shows its word-count distribution.



\subsection{Gold-standard Medical QA Dataset}

For comparison with an open-source medical LM, ChatGPT-5 in extended-thinking mode was used to generate an independent gold-standard dataset of \(100\) medical QA items. Each item contains one direct question and one answer keyword; therefore, a regular-expression search can be used to determine whether a model response is correct based on whether it contains the keyword. The initial generation prompt is provided in the Supplementary Document. 


After the first generation, the generated set is further refined by iteratively prompting ChatGPT-5 to address (1) If it was biased toward certain medical subjects. and (2) If it contained QA pairs that were too field-specific rather than basic and fundamental. The number of samples per discipline in the final dataset and all the question and answering pairs and their keywords are shown in the Supplementary Document.

\subsection{Training and Validation Split}

The \(100\) gold-standard keywords are used to determined the training and validation split. Regular-expression search was applied to the \(110{,}923\) synthetic medical QA pairs. Every matching pair was assigned to validation, and every remaining pair was assigned to training. This procedure excluded all target keywords from QA pairs in the training data while retaining the complete general-knowledge, medical-knowledge, and conversational datasets in the training set.

The resulting validation set contains \(71{,}032\) QA pairs: \(43{,}612\) concise-answer pairs and \(27{,}420\) CoT pairs. The training data contains \(24{,}240\) general-knowledge summaries, \(155{,}046\) medical-knowledge summaries, \(39{,}891\) medical QA pairs, and \(27{,}719\) one-turn conversations. This split supports evaluation on QA for the three-level evaluation of the QA capability of LMs.



\subsection{Rephrased Training Data for Evaluation}

Qwen3-14B \cite{yang2025qwen3} is used to rephrase each question in the training set while preserving its target answer. A candidate was rejected if it was empty, contained other than exactly one terminal question mark, matched the normalized original question, or exceeded \(\max(30,w+10)\) words, where \(w\) is the original question length. Generation was attempted at most \(3\) times per question. This procedure produced \(37{,}829\) valid paraphrases from \(39{,}891\) training QA pairs.

\subsection{Model Architecture and Hyperparameter Tuning}

\begin{figure}[!t]
\centering
\includegraphics[width=0.4\columnwidth]{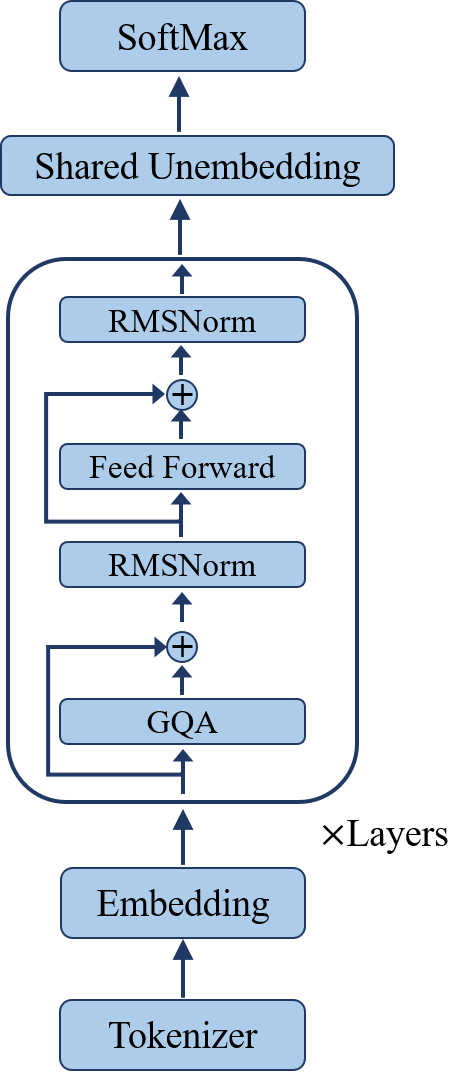}
\caption{The architecture of the decoder-only transformer used in the hyperparameter tuning. 
}
\label{F_Model_Architecture}
\end{figure}

Figure~\ref{F_Model_Architecture} defines the architecture of the decoder-only used in this study. All data in Table~\ref{tab:dataset_word_statistics} is converted to lowercase and tokenized by byte-pair encoding \cite{sennrich2016neural}. 
Each block applies grouped-query attention (GQA) \cite{ainslie2023gqa} with rotary positional encoding \cite{su2024roformer}, adds the residual input, and applies root mean square (RMS) normalization \cite{zhang2019root}. A two-layer feedforward network with Gaussian error linear unit (GELU) activation \cite{hendrycks2016gaussian} is followed by a second residual addition and RMS normalization. A final RMS-normalization layer precedes the output projection, which shares weights with the input embedding matrix.

The hyperparameter tuning used a grid search varying the number of decoder blocks \(L\in\{4,8,16\}\), embedding dimension \(d\in\{512,1024\}\), number of feedforward neurons \(d_{\mathrm{ff}}\in\{1024,2048,4096\}\), query-head count \(H_q\in\{4,8\}\), key-value-head count \(H_{kv}\in\{4,8\}\), and vocabulary size \(V\in\{2048,4096\}\). Four layers provide the smallest number of layers motivated by prior evidence that depth improves lexical generalization through approximately four layers \cite{petty2024impact}. It results in \(56\) different model architectures with fewer than \(100\) million parameters.

Training used dynamic batching, with each batch padded to the length of its longest sequence, subject to a maximum sequence length of \(512\) tokens. The \(512\)-token limit accommodates the synthetic samples, which were designed to contain fewer than approximately \(256\) words.

\begin{figure}[!t]
\centering
\scriptsize
\setlength{\fboxsep}{4pt}

\begin{minipage}[t]{0.48\linewidth}
\textbf{(a) Knowledge data}\par\vspace{2pt}
\fbox{%
\parbox{0.92\linewidth}{%
\raggedright
\placeholder{Summary text}\\
\tok{<|endoftext|>}
}}
\end{minipage}
\hfill
\begin{minipage}[t]{0.48\linewidth}
\textbf{(b) Conversational}\par\vspace{2pt}
\fbox{%
\parbox{0.92\linewidth}{%
\raggedright
\tok{<|user|>}\\
\placeholder{User message 1}\\
\tok{<|assistant|>}\\
\placeholder{Assistant response 1}\\
\tok{<|endoftext|>}
}}
\end{minipage}

\vspace{0.6em}

\begin{minipage}[t]{0.48\linewidth}
\textbf{(c) Concise medical QA}\par\vspace{2pt}
\fbox{%
\parbox{0.92\linewidth}{%
\raggedright
\tok{<|user|>}\\
\placeholder{Question}\\
\tok{<|assistant|>}\\
\tok{<|Thought|>}\\
\tok{<|Answer|>}\\
\placeholder{Answer}\\
\tok{<|endoftext|>}
}}
\end{minipage}
\hfill
\begin{minipage}[t]{0.48\linewidth}
\textbf{(d) Medical QA with CoT}\par\vspace{2pt}
\fbox{%
\parbox{0.92\linewidth}{%
\raggedright
\tok{<|user|>}\\
\placeholder{Question}\\
\tok{<|assistant|>}\\
\tok{<|Thought|>}\\
Step 1: \placeholder{Reasoning step}\\
\hspace*{1em}$\vdots$\\
Step \(K\): \placeholder{Reasoning step}\\
\tok{<|Answer|>}\\
\placeholder{Answer}\\
\tok{<|endoftext|>}
}}
\end{minipage}

\caption{Templates showing how the text is formatted for training for (a) knowledge summaries, (b) one-turn conversations, (c) concise-answer medical QA pairs, and (d) CoT medical QA pairs. 
}
\label{fig:training_templates}
\end{figure}


All \(56\) models were trained on a single NVIDIA A100 GPU with \(40\) GB of memory using 32-bit floating-point precision, cross-entropy loss, and AdamW \cite{loshchilov2018decoupled} with \(\beta_1=0.9\), \(\beta_2=0.999\), and weight decay \(0.1\). The gradient-accumulation factor was \(1\), and the gradient-vector norm was clipped at \(1\). A cosine schedule with \(1{,}000\) linear warmup steps from \(10^{-5}\) to \(10^{-4}\), followed by decay to \(10^{-5}\) by epoch \(15\) is used. Training started with batch size \(64\); if memory was insufficient, the batch size was halved and the run was restarted. Each run ended after \(15\) epochs or \(12\) hours, whichever occurred first, and the selection of the model used the checkpoint with the minimum validation loss. After model selection, the selected architecture was trained for the three-level evaluation and comparison using a cosine learning-rate schedule with 500 linear warm-up steps, as determined by tuning the number of warm-up steps while holding the initial and final learning rates and all other settings fixed. The vocabulary in the tokenizer contains \texttt{[PAD]}, \texttt{[UNK]}, \texttt{<|endoftext|>}, \texttt{<|user|>}, \texttt{<|assistant|>}, \texttt{<|Thought|>}, and \texttt{<|Answer|>} as special tokens. Figure~\ref{fig:training_templates} shows how these tokens delimit each type of the data. 

\section{Results and Discussion}

\subsection{Results of Hyperparameter Tuning}

\begin{figure}[!t]
\centering
\includegraphics[width=0.65\columnwidth]{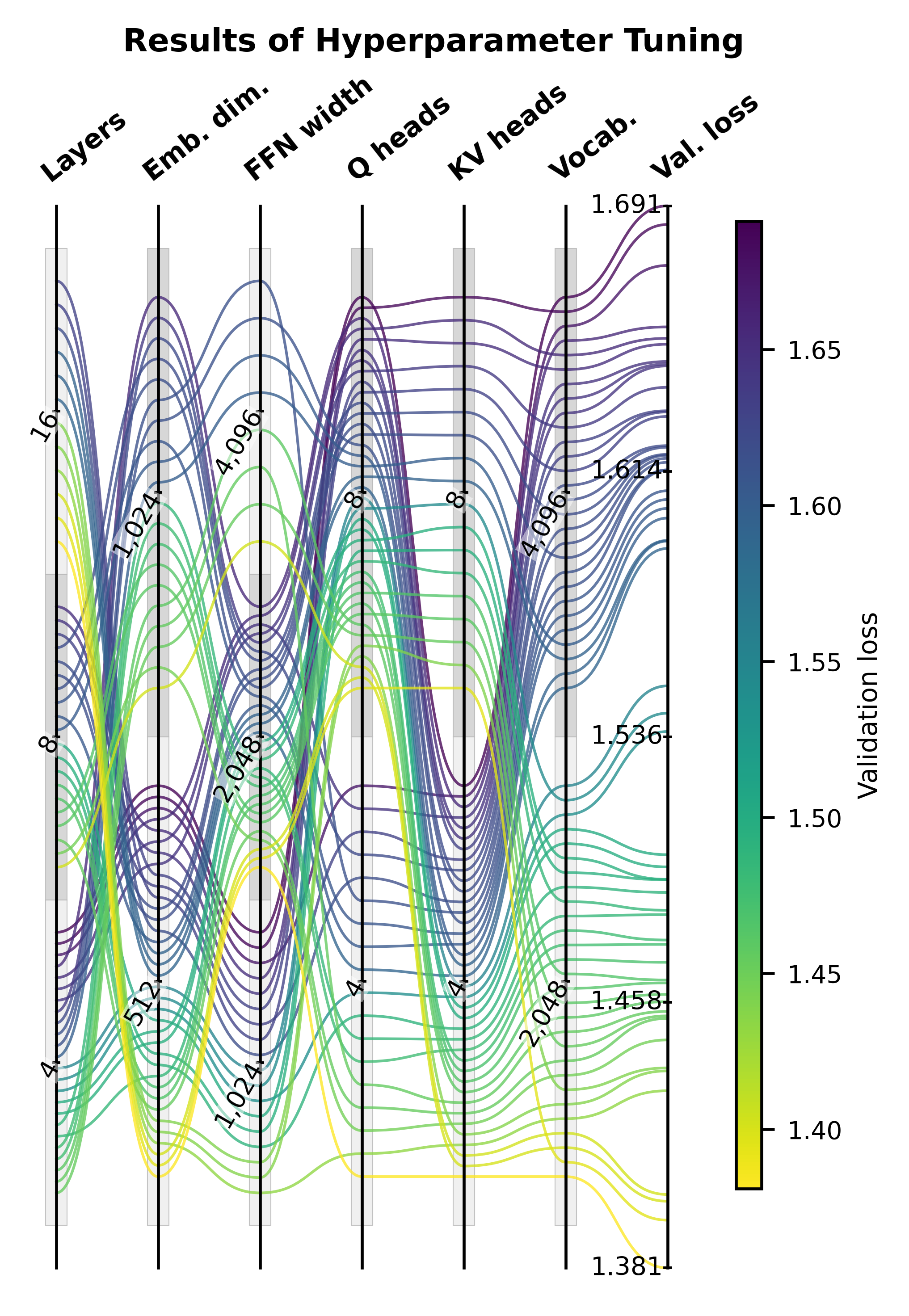}
\caption{Parallel-coordinates visualization of the results of hyperparameter-tuning for models containing fewer than 100 million parameters. Each curve represents one trained model configuration, and its intersections with the vertical axes indicate the number of decoder layers (layers), embedding dimension (Emb. dim.), number of feedforward neurons (FFN width), numbers of query (Q heads) and key-value heads (KV heads), vocabulary size (Vocab.), and lowest validation loss (Val. loss) attained during training. Curves are colored according to the lowest validation loss, with yellow indicating lower loss and purple indicating higher loss.}
\label{F_Hyperparameter_Tuning}
\end{figure}


The results of architectural-hyperparameter tuning are presented in Figure~\ref{F_Hyperparameter_Tuning}. Fifty-six architectures containing fewer than \(100\) million parameters were evaluated over the specified hyperparameter ranges. Figure~\ref{F_Hyperparameter_Tuning} shows the relationship between each architectural configuration and its minimum validation loss, which ranged from approximately \(1.38\) to \(1.69\). Lower validation losses were generally associated with a higher number of decoder layers, smaller embedding dimensions, fewer heads, and smaller vocabulary sizes. In contrast, no clear monotonic relationship was observed between the feedforward neurons and validation loss. Within the evaluated search space, the number of decoder layers showed the most consistent association with lower validation loss. The architecture achieving the lowest validation loss was selected for downstream evaluation, which contains \(16\) decoder layers, an embedding dimension of \(512\), \(2{,}048\) feedforward neurons, \(4\) query and key-value heads, and a vocabulary size of \(2{,}048\), for a total of \(51{,}470{,}336\) parameters.

\begin{figure}[!t]
\centering
\includegraphics[width=0.8\columnwidth]{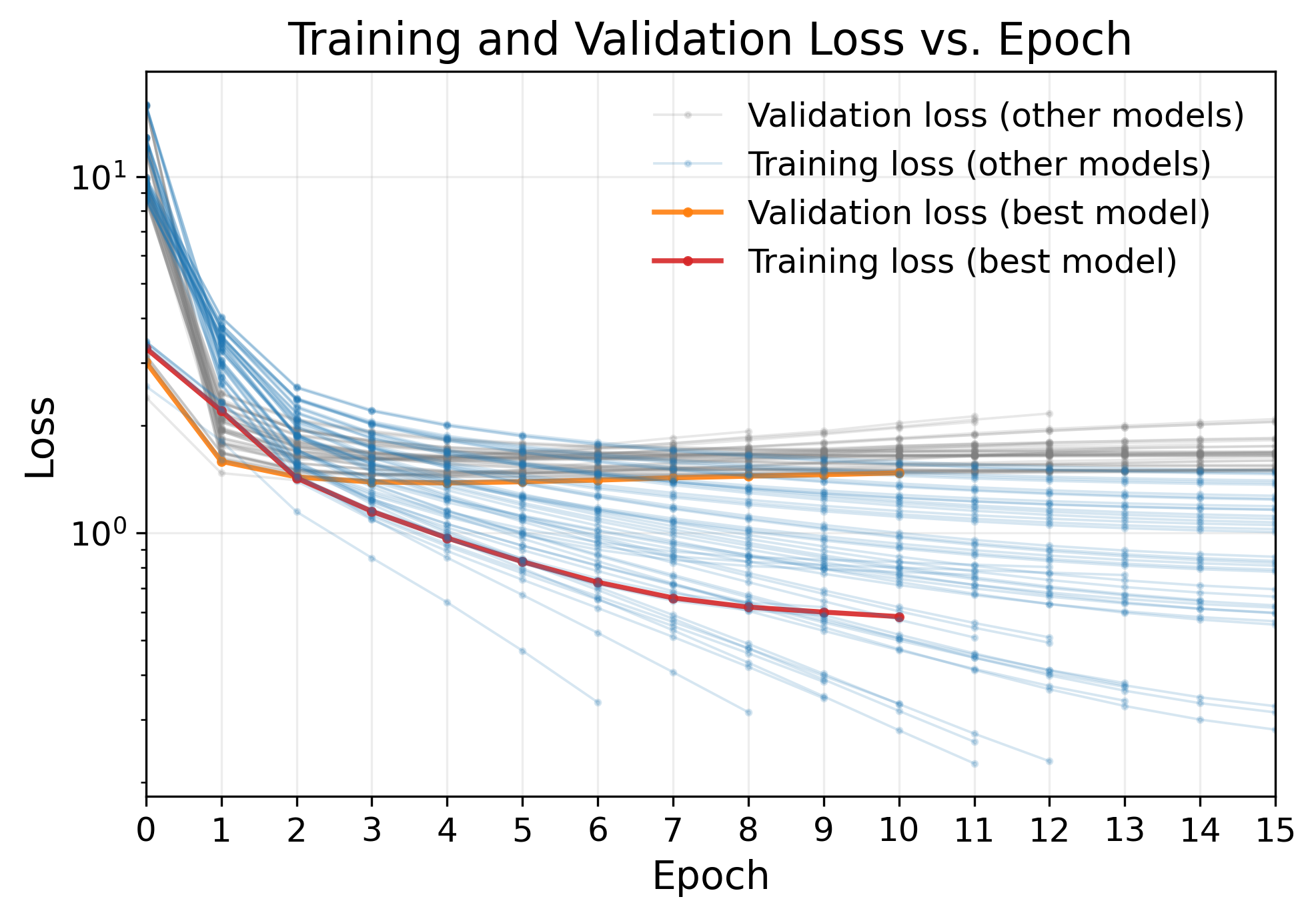}
\caption{Validation and training loss curves for the evaluated models. The best model, selected by the lowest validation loss, is highlighted, while the remaining models are shown with lighter curves. The vertical axes use logarithmic scales.}
\label{fig:loss_curves}
\end{figure}

Figure~\ref{fig:loss_curves} compares the validation and training losses across epochs for all evaluated models. The smoothly decreasing training-loss curves, without substantial oscillation or divergence, indicate that the selected training hyperparameters provide stable optimization. The rapid initial reduction in both training and validation losses further suggests that the learning rates are sufficiently large to enable effective convergence. Most validation losses reach their minima within the first few epochs and subsequently plateau or increase slightly while the training losses continue to decrease, indicating the onset of overfitting. 

\begin{table*}[t]
\centering
\caption{Representative medical question-answering examples for the three
capability levels and the model comparison.}
\label{tab:qualitative_qa_examples}
\scriptsize
\setlength{\tabcolsep}{2pt}
\renewcommand{\arraystretch}{0.96}

\begin{tabularx}{\textwidth}{
    @{}
    >{\raggedright\arraybackslash}p{0.115\textwidth}
    >{\raggedright\arraybackslash}p{0.115\textwidth}
    Y
    >{\raggedright\arraybackslash}p{0.27\textwidth}
    @{}
}
\toprule
\textbf{Evaluation condition}
& \textbf{Question}
& \textbf{Model response}
& \textbf{Reference answer} \\
\midrule

\textbf{Level 1}\par
Training-set QA memorization
&
Why do kidneys help remove drugs from the body?
&
kidneys filter drugs from the blood into urine, which is then stored in the bladder and excreted through the ureters into urine. this process helps eliminate drugs from the body.
&
Kidneys filter blood to remove waste and excess substances. They trap drugs in tiny blood vessels and pass them into urine, which exits the body. This process clears drugs that are water-soluble or broken down into forms the body can eliminate. \\[-1pt]

\textbf{Level 2}\par
Paraphrase generalization
&
How do kidneys facilitate the elimination of drugs from the body?
&
kidneys filter blood to remove waste products and drugs, which are then excreted through urine. this process helps eliminate drugs from the body.
&
Same reference answer as Level 1. \\[1pt]

\textbf{Level 3}\par
Knowledge-based generalization to unseen QA
&
A nerve consists of what type of structures?
&
a nerve is a bundle of axons that connect the brain to muscles, organs, and skin. each axon is a long, thread-like structure that transmits electrical signals to coordinate body functions.
&
A nerve is a bundle of axons, which are long extensions of neurons that transmit electrical signals between the brain/spinal cord and other body parts. \\

\midrule

\textbf{Gold-standard}\par
Model comparison
&
What building block is used to make proteins?
&
\textbf{Selected model (training QA only):}
tissue is a protein made from amino acids, which the body uses for building and repairing tissues.
\par\vspace{1pt}
\textbf{Selected model (all QA):}
proteins are made of amino acids linked by peptide bonds. each amino acid connects to the next through peptide bonds, which form through a process called dehydration synthesis.
\par\vspace{1pt}
\textbf{BioGPT:}
The role of the C-terminal domain in the folding of the protein.
&
amino acid \\

\bottomrule
\end{tabularx}
\end{table*}

\subsection{Three Levels of LM Capability in Medical Question-answering}

\begin{figure}[!t]
\centering
\includegraphics[width=0.9\columnwidth]{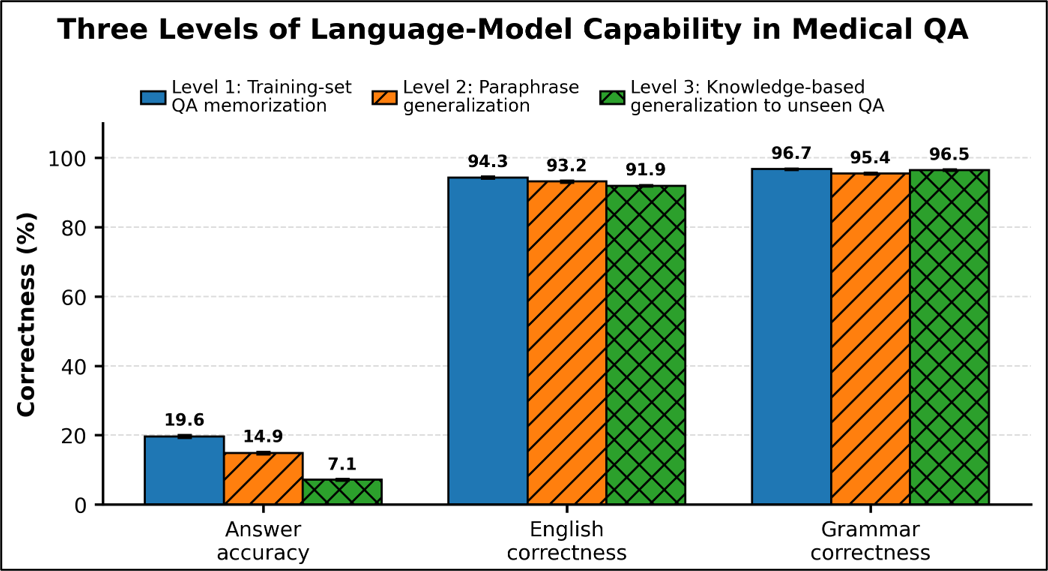}
\caption{Evaluation of three levels of language-model capability in medical QA. Level~1 measures memorization of QA pairs included in the training set; Level~2 measures generalization to paraphrased questions from the training set with unchanged target answers; and Level~3 measures generalization to unseen QA pairs. ChatGPT-5 assigned each response a binary score for answer accuracy, English correctness, and grammar correctness. Bars show the percentage of responses scored \(1\), and error bars denote \(95\%\) percentile bootstrap confidence intervals based on \(10{,}000\) resamples. The number of data points are \(N_1=39{,}891\), \(N_2=37{,}829\), and \(N_3=71{,}032\), from the first to the third level, respectively.}
\label{fig:three_level_qa_capabilities}
\end{figure}

Figure~\ref{fig:three_level_qa_capabilities} evaluates the selected model from the hyperparameter tuning on three increasingly demanding capabilities: memorization of training QA pairs, generalization to paraphrased training questions, and knowledge-based generalization to unseen QA pairs. At Level~1, answer accuracy was \(19.62\%\) across \(N_1=39{,}891\) training QA pairs, with a \(95\%\) bootstrap confidence interval (CI) of \([19.23\%, 20.01\%]\). This result quantifies the model's ability to reproduce answers to QA pairs observed during training.
At Level~2, answer accuracy was \(14.86\%\) across \(N_2=37{,}829\) paraphrased training questions (CI: \([14.50\%, 15.22\%]\)), which was \(4.76\) percentage points lower than at Level~1. This level additionally requires the model to recognize the same information need after the original question has been reformulated and to produce the unchanged target answer.
At Level~3, answer accuracy was \(7.14\%\) across \(N_3=71{,}032\) unseen QA pairs (CI: \([6.95\%, 7.33\%]\)). These QA pairs were excluded from training, whereas knowledge associated with their medical topics was included in the medical-knowledge portion of the training set. 
The monotonic decrease in answer accuracy from \(19.62\%\) to \(14.86\%\) and \(7.14\%\) is consistent with the intended ordering of the three levels by increasing capability requirements. 
Together, these results support the proposed hierarchy of memorizing directly trained QA associations, generalizing those associations across question reformulations, and applying learned knowledge to unseen QA pairs.

Linguistic quality remained consistently high across the three levels. English correctness was \(94.32\%\), \(93.17\%\), and \(91.94\%\) at Levels~1--3, respectively, while grammatical correctness was \(96.73\%\), \(95.43\%\), and \(96.47\%\). All six linguistic-quality measurements exceeded \(91\%\), indicating that the decrease in answer accuracy was not accompanied by a comparable decline in linguistic quality and that the selected model generally generated coherent English.

Representative model responses and their corresponding reference answers for the three capability levels are presented in the first three rows of Table~\ref{tab:qualitative_qa_examples}.

\subsection{Comparison on Gold-standard Questions with BioGPT}

\begin{figure}[!t]
\centering
\includegraphics[width=0.9\columnwidth]{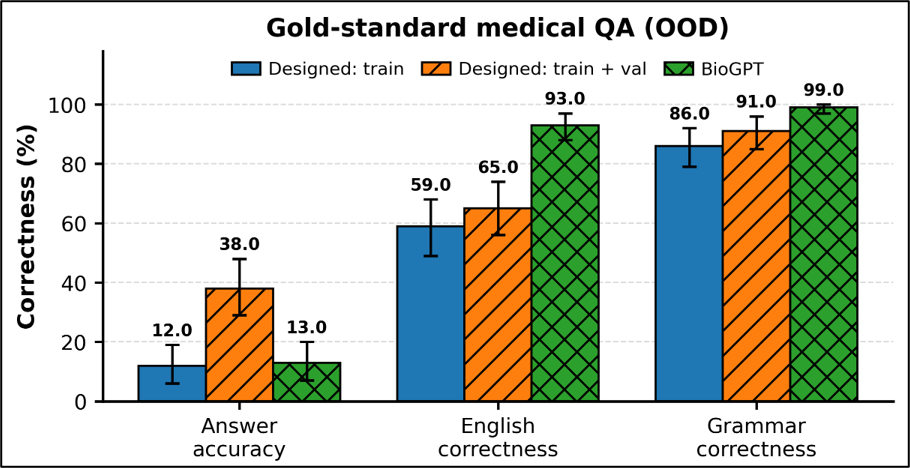}
\caption{Performance of generalization on \(100\) Gold-standard medical questions that were absent from the training and validation sets and were generated by ChatGPT rather than the Qwen3-14B \cite{yang2025qwen3} teacher model used to generate the training and validation data. The designed model contains \(51{,}470{,}336\) parameters, whereas BioGPT contains approximately \(347\) million parameters. Bars show the percentages of responses assigned a binary score of \(1\) by ChatGPT-5 for answer accuracy, English correctness, and grammar correctness; error bars denote \(95\%\) percentile bootstrap confidence intervals based on \(10{,}000\) resamples. 
}
\label{fig:goldstandard_ood_evaluation}
\end{figure}

Figure~\ref{fig:goldstandard_ood_evaluation} evaluates performance on a separately generated Gold-standard dataset. Its \(100\) questions were generated by ChatGPT-5, whereas the synthetic training and validation QA pairs were generated by Qwen3-14B. In addition, none of the Gold-standard questions appears in either training and validation set. The evaluation therefore measures performance on questions generated independently of the synthetic QA data used for training and validation.

The selected architecture contains \(51{,}470{,}336\) parameters, whereas BioGPT contains approximately \(347\) million parameters and is therefore approximately \(6.7\) times larger. When the selected architecture was trained using only the training set, it correctly answered \(12\) of the \(100\) Gold-standard questions according to the evaluation from ChatGPT-5 (95\% CI: \([6\%,19\%]\)) and \(8\) responses contain the correct keyword. BioGPT achieved \(13\) correct answers under each evaluation method, with a semantic-evaluation CI of \([7\%,20\%]\). Thus, the answer accuracies of these two models differed by only \(1\) percentage point, and their confidence intervals overlapped.

The same selected architecture was trained for \(15\) epochs using the union of the training and validation set. Its semantic accuracy, as evaluated by ChatGPT-5, increased from \(12\%\) to \(38\%\) (95\% CI: \([29\%,48\%]\)), while its keyword accuracy, defined as the percentage of responses containing the answer keyword, increased from \(8\%\) to \(34\%\). Thus, both measures increased by \(26\%\), demonstrating the benefit of including more QA pairs in the training data. The union-trained model also exceeded BioGPT by \(25\) percentage points in semantic accuracy and \(21\) percentage points in keyword accuracy.

BioGPT achieved English- and grammar-correctness scores of \(93\%\) and \(99\%\), respectively. The corresponding scores were \(59\%\) and \(86\%\) for the selected architecture trained on the training set and \(65\%\) and \(91\%\) after the validation set was added to the training. Thus, the inclusion of additional QA pairs improved both answer correctness and linguistic quality. Overall, the results show that the \(51{,}470{,}336\)-parameter model achieved higher medical-answer accuracy than the approximately \(6.7\)-times-larger BioGPT when all available synthetic QA pairs were used for training, while BioGPT maintained a higher correctness on English and grammar. A representative example on the gold-standard dataset comparing the selected models with BioGPT is presented in the final row of Table~\ref{tab:qualitative_qa_examples}.

\subsection{Local Deployment on a Humanoid Robot}

\begin{figure}[t]
    \centering
    \includegraphics[
        width=0.3\columnwidth
    ]{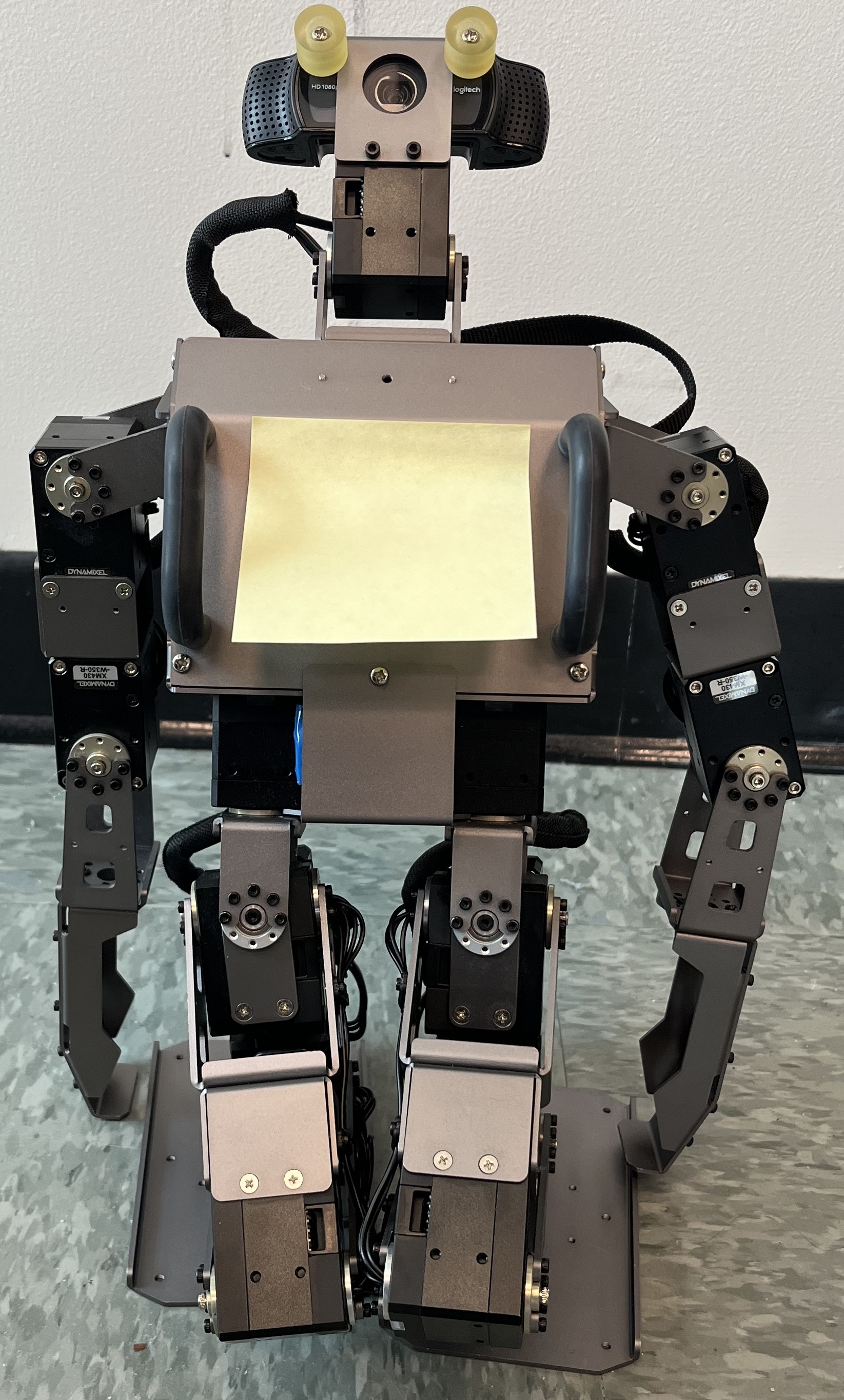}
    \caption{ROBOTIS OP3 humanoid robot used as the platform for local,
    voice-controlled medical question answering. 
    }
    \label{fig:op3_platform}
\end{figure}

The selected \(51{,}470{,}336\)-parameter LM was deployed on a ROBOTIS OP3 Humanoid Robot \cite{robotis_op3} as shown in Figure~\ref{fig:op3_platform} equipped with an Intel Core i3-6100U CPU, \(6.4\)~GB of available RAM, and Linux Mint~18.1. The Vosk small English model \cite{vosk2020} is used for offline speech-to-text (STT) processing of 16-kHz mono audio. After detecting the wake word ``Question'' and completing the standing motion, the system cleared buffered audio, waited \(0.5\)~s, and listened for a question with a \(20\)-s timeout. Local LM inference used two CPU threads, greedy decoding, and a maximum of \(23\) generated tokens. eSpeak \cite{espeak} is used for offline text-to-speech (TTS) synthesis at a rate of \(135\) words per minute.

A video of an end-to-end test is provided in the supplementary material. In the demonstration, the user said ``Question,'' prompting the robot to stand. The TTS from Google Translate on a smartphone was then used to ask, ``What vital sign measures the force of blood against artery walls?'' The robot repeated the question and responded, ``Answer. Blood pressure measures the force of blood pushing against artery walls.'' It then sat and returned to standby to await the next occurrence of the wake word ``Question.'' This test demonstrates one complete cycle of wake-word detection, motion control, STT, local LM inference, TTS, and return to standby.

\section{Conclusion}

This study proposes a reproducible workflow for designing and training decoder-only medical LMs with fewer than \(100\) million parameters from scratch using only open-source resources. The workflow combines \(24{,}240\) general-knowledge summaries, \(155{,}046\) medical-knowledge summaries, \(110{,}923\) medical QA pairs, and \(27{,}719\) one-turn conversations; evaluates \(56\) architectures; and selects a \(16\)-layer, \(51{,}470{,}336\)-parameter model by minimum validation loss. A three-level evaluation is proposed to separate memorization of QA pairs in the training set, generalization on paraphrased QA pairs in the training set, and generalization to unseen QA pairs with knowledge for answering those questions presented in the training set. On the independently generated gold-standard dataset, expanding training data using all synthetic QA pairs increases answer accuracy from \(12\) of \(100\) to \(38\) of \(100\) and outperforms BioGPT, while the architecture remains approximately \(6.7\) times smaller than BioGPT. The successful local execution of the designed LM deployed on a ROBOTIS OP3 humanoid robot demonstrated the feasibility of on-device voice-based medical QA.
Local execution reduces dependence on network connectivity and allows user queries to be kept on device
The data construction, hyperparameter tuning, and the evaluation on the proposed  three-level QA capability also provide reproducible experimental procedure for studying small domain-specific LMs. 

\section*{Availability of Supplementary Materials}

The supplementary document, source code, research data,
and video demonstration of the medical language model
deployed on the ROBOTIS OP3 humanoid robot are available
at \url{https://github.com/YenCheHsiao/NanoMedicalLM}.

\FloatBarrier
\bibliographystyle{aaai2027}
\bibliography{aaai2027}
\end{document}